\documentclass[letterpaper]{article} 
\usepackage{aaai2027}  
\usepackage[hyphens]{url}  
\usepackage{graphicx} 
\usepackage{natbib}  
\usepackage{caption} 
\usepackage{algorithm}
\usepackage{algorithmic}
\usepackage{amsmath}
\usepackage{newfloat}
\usepackage{listings}
\DeclareCaptionStyle{ruled}{labelfont=normalfont,labelsep=colon,strut=off} 
\floatstyle{ruled}
\newfloat{listing}{tb}{lst}{}
\floatname{listing}{Listing}

\usepackage{booktabs}

\title{Progressive 4D Gaussian Splatting for Dynamic Scene Rendering}

\author{
    Jiacong Chen\textsuperscript{\rm 1,\rm 3}\equalcontrib,
    Xipeng Fan\textsuperscript{\rm 2}\equalcontrib,
    Qingyu Mao\textsuperscript{\rm 2},
    Shuai Liu\textsuperscript{\rm 1,\rm 3},
    Xiandong Meng\textsuperscript{\rm 4},\\
    Fanyang Meng\textsuperscript{\rm 4},
    Youneng Bao\textsuperscript{\rm 2}\corresponding,
    Yongsheng Liang\textsuperscript{\rm 1,\rm 2,\rm 3}
}

\affiliations{
    \textsuperscript{\rm 1}College of Applied Technology, Shenzhen University\\
    \textsuperscript{\rm 2}College of Electronics and Information Engineering, Shenzhen University\\
    \textsuperscript{\rm 3}Guangdong Engineering Technology Research Center of Edge Intelligence, Shenzhen Technology University\\
    \textsuperscript{\rm 4}Pengcheng Laboratory\\
    2210434045@email.szu.edu.cn, baoyn@szu.edu.cn
}

\begin{document}
\maketitle

\begin{abstract}
4D Gaussian Splatting (4DGS) has achieved high photorealistic representation and impressive rendering speed for dynamic scene reconstruction.
However, existing 4DGS-based methods are designed for fixed-rate representations, which prevents transmission for on-demand applications unless multiple rate-specific models are generated.
In this paper, we propose Prog4DGS, a post-hoc framework that converts pretrained 4DGS representations into a single progressive representation, enabling flexible rate-quality control across multiple operating points.
Prog4DGS achieves this by decomposing Gaussians into a compact base layer and successive enhancement layers, enabling progressive transmission of the representation.
To construct effective progressive layers, we first introduce spatio-temporal importance-guided layering, which jointly considers spatial and temporal Gaussian contributions to organize primitives into ordered layers.
Based on these ordered layers, we propose a stochastic level distillation strategy to refine the reconstructed quality of early levels by aligning them with the complete Gaussian model.
Additionally, to facilitate progressive transmission, the refined layers are further compacted by progressive Gaussian layer compression while preserving reconstruction quality across progressive levels.
Extensive experiments on multiple datasets and 4DGS baselines demonstrate that Prog4DGS delivers high-fidelity rendering across progressive levels, while substantially reducing storage cost compared with existing 4DGS-based methods.
\end{abstract}

\begin{links}
    \link{Project page}{https://qimo466-glitch.github.io/Prog4DGS-project/}
\end{links}

\section{Introduction}
\label{Sec: introduction}
Reconstructing dynamic scenes from multi-view videos has attracted increasing attention in computer vision and graphics due to its broad applications in virtual and augmented reality.
Recently, 3D Gaussian Splatting (3DGS)~\cite{kerbl20233d} has become a promising representation paradigm for novel view synthesis.
Benefiting from its high visual fidelity and real-time rendering capability, subsequent studies have developed 4D Gaussian Splatting (4DGS)~\cite{yang2024real, duan20244d, oh2025hybrid} for dynamic scene reconstruction. 
These methods represent time-varying scenes with explicit spatio-temporal Gaussians, effectively capturing both static and dynamic elements and achieving photo-realistic visual quality.

\begin{figure}[!t]
\centering
\includegraphics[width=\columnwidth]{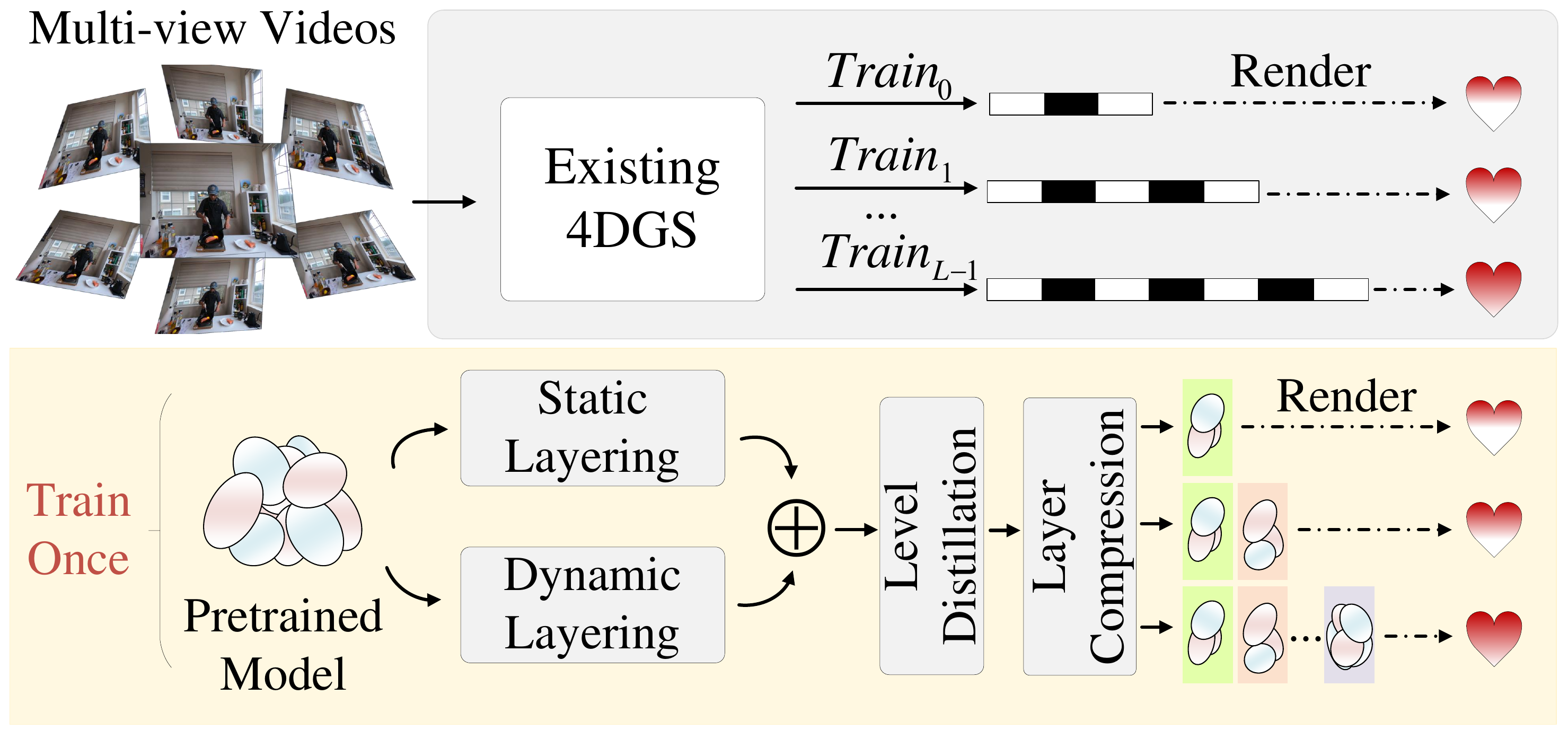}
\caption{Comparison of existing single-rate 4DGS methods and Prog4DGS. Existing methods require separate models for different quality targets, whereas Prog4DGS enables scalable quality control and progressive refinement within a single compressed model.}
\label{fig:lod_progressive}
\end{figure}

However, 4DGS-based methods often require millions of Gaussians and additional temporal attributes to reconstruct dynamic scenes with high fidelity, resulting in substantial storage and transmission overhead.
To address this issue, recent methods reduce the redundancy of dynamic Gaussian representations by pruning low-contribution Gaussians~\cite{yuan20261000+}, designing compact spatio-temporal parameterizations~\cite{zhang2025mega}, and using time-invariant 3D Gaussians for static regions~\cite{oh2025hybrid, zheng2026constrained}. 
These strategies effectively reduce storage overhead while preserving rendering quality.

Despite these advancements, existing methods still exhibit limitations. 
First, these methods are optimized for a single rate target and produce a fixed-size compressed model. 
To support different bandwidth or device budgets, multiple rate-specific models must be repeatedly generated and stored, introducing redundant computation and storage overhead.
Second, these representations require the complete bitstream before decoding and rendering.
During transmission, partial bitstreams cannot be decoded into a usable subset of Gaussians for rendering, preventing early previews and progressive quality refinement.

To address these limitations, we propose Progressive 4D Gaussian Splatting (Prog4DGS), a post-hoc framework that converts pretrained 4DGS models into a single progressive representation for dynamic scene rendering.
Since a dynamic scene is represented by a set of explicit Gaussians, this representation can be decomposed into a compact base layer and a series of enhancement layers. 
The base layer provides an initial approximation of the scene, while subsequent enhancement layers progressively recover spatial and temporal details.
As a result, a single Gaussian model can support multiple quality levels through progressive transmission, avoiding separate models for different rate targets and enabling progressive decoding.

To accomplish this, Prog4DGS first performs progressive Gaussian layering on a pretrained 4DGS model. 
An arbitrary partition of Gaussians may degrade early level representations, since different Gaussians contribute unequally to dynamic scene representation.
Therefore, we propose Spatio-Temporal Importance-guided Layering, which estimates the contribution of each Gaussian from both spatial and temporal characteristics and constructs progressive Gaussian layers according to the estimated importance.
Although importance-guided layering provides a reasonable ordering of Gaussians, it only reorganizes a model that was originally optimized as a complete set. 
As a result, the early level representations may still be insufficient for faithful reconstruction when rendered independently.
To refine early level representations, we introduce a Stochastic Level Distillation strategy, which aligns sampled cumulative layer sets with the complete Gaussian model and improves the visual fidelity of early levels.
For compact storage and transmission, we further develop Progressive Gaussian Layer Compression, which applies conservative coding to early layers and more compact coding to later enhancement layers to form a progressive stream.

Our major contributions can be summarized as follows:
\begin{itemize}
\item We propose Prog4DGS, a post-hoc progressive compression framework that converts pretrained 4DGS models into a single representation, enabling scalable rate-quality control for dynamic scene rendering and improving practicality under varying delivery constraints.

\item We introduce spatio-temporal importance-guided layering for assigning Gaussians to progressive layers, stochastic level distillation for refining representation quality at each level, and progressive Gaussian layer compression for compact progressive transmission.

\item We evaluate Prog4DGS on three 4DGS baselines across multiple dynamic scene datasets. 
The results show that Prog4DGS enables progressive quality refinement from a single compressed model with substantial storage reduction and competitive rendering quality.
\end{itemize}

\section{Related Work}
\label{Sec: related work}

\subsection{Dynamic Scene Reconstruction}
\label{Sec: dynamic 3d scene reconstruction}
Dynamic novel view synthesis presents a significant challenge due to temporal variations across input images captured at different times.
Recent advancements have extended NeRF~\cite{mildenhall2021nerf} to dynamic scene reconstruction by mapping spatio-temporal coordinates to color and density~\cite{attal2023hyperreel, park2021hypernerf, cao2023hexplane, li2022streaming}.
However, these NeRF-based methods are constrained in practical applications due to slow rendering speeds.
To address this limitation, some recent methods introduce deformable 3DGS for dynamic scene reconstruction by combining a canonical Gaussian field with a deformation field that predicts time-dependent Gaussian attributes~\cite{wu20244d, bae2024per, cho20264d, liu2026light4gs, chen2026motion}.
Meanwhile, a series of recent works directly optimize spatio-temporal Gaussians to model both static and dynamic scene content~\cite{yang2024real, luiten2024dynamic, li2024spacetime, xu2024representing, wang2025freetimegs, oh2025hybrid}.
Despite their high reconstruction quality and fast rendering speed, these methods typically require a large number of Gaussians and additional temporal attributes, which increases storage cost and complicates transmission.

\subsection{Gaussian Splatting Compression}
\label{Sec: gaussian splatting compression}
Since high-fidelity 3DGS-based reconstruction typically requires millions of Gaussians and incurs excessive storage cost, subsequent studies have explored to address this issue.
Existing methods can be broadly categorized into post-processing-based methods~\cite{fan2024lightgaussian} and neural contextual coding-based methods~\cite{chen2024hac}.
Post-processing-based approaches compress an optimized Gaussian representation by pruning unimportant Gaussians~\cite{fan2024lightgaussian, lee2024compact} or spherical harmonic coefficients~\cite{fan2024lightgaussian, wang2024end}, applying vector quantization~\cite{girish2024queen, niedermayr2024compressed} to reduce parameter precision, and introducing entropy coding~\cite{niedermayr2024compressed, wang2024end} to further encode quantized symbols. 
Beyond independently processing each primitive, structure-aware approaches exploit spatial organization through anchor-based modeling~\cite{lu2024scaffold, chen2024hac, liu2024compgs, hu2025excavating}, spatial feature fields~\cite{morgenstern2024compact, lee2025compression, zhan2025cat}, and hierarchical encoding~\cite{ren2024octree, xie2024mesongs} to represent Gaussian attributes in a more compact form.
More recently, compression techniques have been extended to 4DGS. 
Existing 4DGS-based compression methods utilize temporal and view-dependent cues to remove redundant spatio-temporal Gaussians~\cite{yuan20261000+}, introduce compact color representations to reduce temporal-domain redundancy~\cite{zhang2025mega}, and represent static regions with time-invariant 3D Gaussians to avoid unnecessary temporal parameters~\cite{oh2025hybrid}.
Nevertheless, these methods typically produce a fixed compressed model for one rate target, making it difficult to support incremental quality refinement in streaming scenarios.

\begin{figure*}[!t]
\centering
\includegraphics[width=0.98\textwidth]{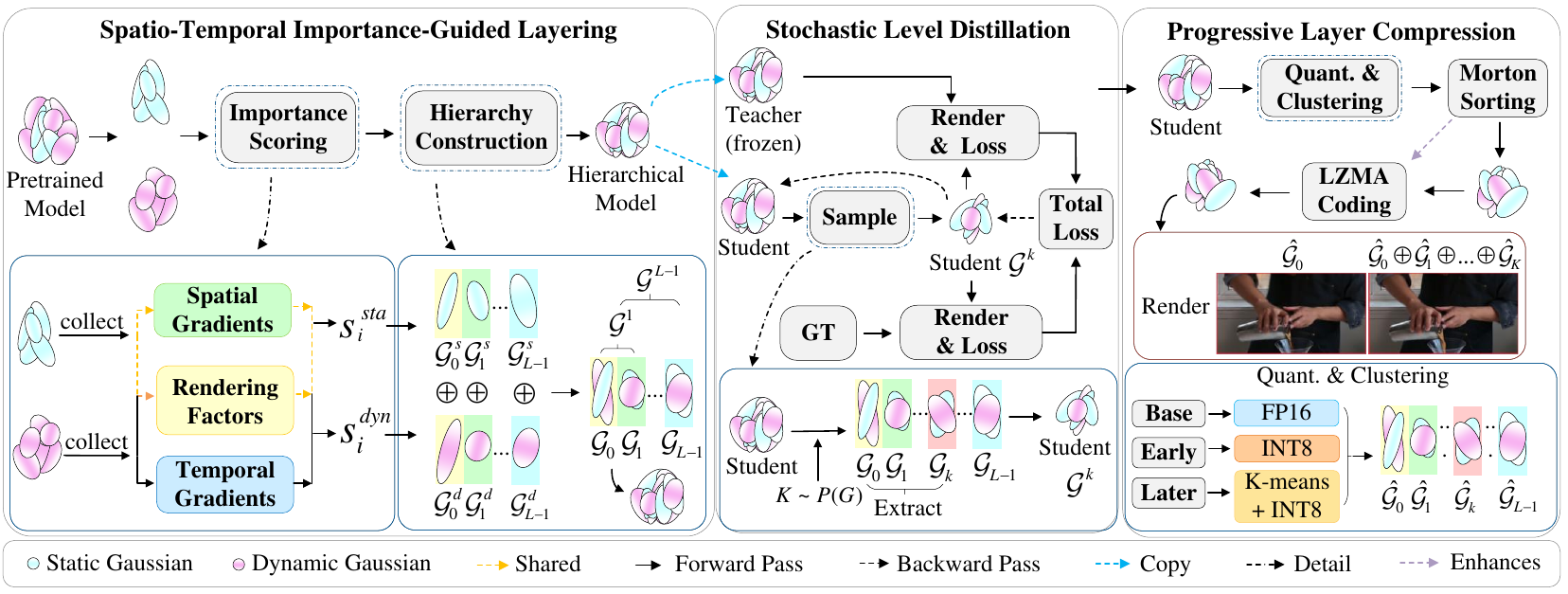}
\caption{Overview of the proposed Prog4DGS pipeline. Given a pretrained dynamic Gaussian model, Prog4DGS first estimates spatio-temporal Gaussian importance and constructs a progressive hierarchy with a compact base layer and successive enhancement layers. 
Stochastic level distillation then refines the quality of early decoded levels by aligning them with the complete Gaussian model. 
Finally, progressive Gaussian layer compression compacts each layer for efficient progressive transmission while preserving reconstruction quality.}
\label{fig:pipeline}
\end{figure*}

\subsection{Progressive Gaussian Splatting}
\label{Sec: progressive 3dgs}
Recent works have explored progressive or scalable 3DGS representations for adapting Gaussian models to different storage and bandwidth budgets. 
GoDe~\cite{di2025gode} constructs a multi-level Gaussian hierarchy through gradient-informed masking, enabling scalable compression across different rate points. 
PCGS~\cite{chen2026pcgs} progressively improves reconstruction quality by incrementally decoding additional anchors and refining attribute quantization. 
RAVE~\cite{tran2026rave} further studies rate-adaptive visual encoding, allowing 3DGS models to operate at different bitrates without retraining. 
However, these methods are mainly designed for static scenes and do not explicitly consider temporal variations in dynamic Gaussian representations. 

For dynamic scenes, 4DGCPro~\cite{zheng20264dgcpro} introduces a dedicated progressive 4DGS codec that constructs its hierarchy based on keyframe-level spatial attributes, ignoring the Gaussians with significant temporal contributions beyond the selected keyframes.
In contrast, Prog4DGS provides a post-hoc, backbone-agnostic framework that can be directly applied to existing pretrained 4DGS representations, converting them into progressive representations without redesigning a dedicated codec for each backbone.

\section{Methods}
\label{Sec: methods}
As shown in Fig.~\ref{fig:pipeline}, Prog4DGS is designed for scalable delivery of 4DGS-based dynamic scene representations, producing compact progressive streams that can be decoded at
multiple quality levels.
We first review the 4DGS representation and rendering formulation, and present the overview of our Prog4DGS.
Then, we introduce spatio-temporal importance-guided layering to organize Gaussians into progressive layers according to their spatial and temporal contributions.
We further present stochastic level distillation to refine layer-wise representations with guidance from the complete model. 
Finally, we develop progressive Gaussian layer compression, which compacts the layers into a cumulative stream for efficient transmission.

\subsection{Overview}
\label{Sec: overview}
Our Prog4DGS framework is built on 4DGS-based representations~\cite{oh2025hybrid, yang2024real, lee2024fully}. 
These methods employ explicit Gaussians to model a time-varying scene and define Gaussian attributes over time. 
At a queried timestamp $t$, the corresponding rendering Gaussian set is given by:
\begin{equation}
\mathcal{G}(t)
=
\mathcal{G}^{\mathrm{sta}}
\cup
\mathcal{G}^{\mathrm{dyn}}(t),
\end{equation}
where $\mathcal{G}^{\mathrm{sta}}$ contains time-invariant static Gaussians and
$\mathcal{G}^{\mathrm{dyn}}(t)$ contains dynamic Gaussians at timestamp $t$.
For methods without an explicit static component, $\mathcal{G}^{\mathrm{sta}}$ can be treated as an empty set.
Each Gaussian in $\mathcal{G}(t)$ is parameterized as:
\begin{equation}
\mathcal{G}_i(t)=
(\boldsymbol{\mu}_i(t),\mathbf{R}_i(t),\mathbf{s}_i(t),
\mathbf{f}_i(t),\alpha_i(t)),
\end{equation}
where $\boldsymbol{\mu}_i(t)$, $\mathbf{R}_i(t)$, $\mathbf{s}_i(t)$,
$\mathbf{f}_i(t)$, and $\alpha_i(t)$ denote the center, rotation, scale,
appearance feature, and opacity, respectively. For static Gaussians, these
attributes are independent of $t$.

The spatial influence of the $i$-th Gaussian at timestamp $t$ is defined by:
\begin{equation}
G_i(\mathbf{x},t)
=
\exp\left(
-\frac{1}{2}
(\mathbf{x}-\boldsymbol{\mu}_i(t))^{\top}
\boldsymbol{\Sigma}_i^{-1}(t)
(\mathbf{x}-\boldsymbol{\mu}_i(t))
\right).
\end{equation}
The covariance matrix $\boldsymbol{\Sigma}_i(t)$ encodes the spatial extent and
orientation of the Gaussian, and is constructed from rotation and scale as:
\begin{equation}
\boldsymbol{\Sigma}_i(t)
=
\mathbf{R}_i(t)\mathbf{S}_i(t)\mathbf{S}_i^{\top}(t)\mathbf{R}_i^{\top}(t),
\quad
\mathbf{S}_i(t)=\mathrm{diag}(\mathbf{s}_i(t)).
\end{equation}
During rendering, these Gaussians are projected onto the image plane. For a
camera with world-to-camera transformation $\mathbf{W}$, the projected
covariance is approximated as:
\begin{equation}
\boldsymbol{\Sigma}'_i(t)
=
\mathbf{J}\mathbf{W}\boldsymbol{\Sigma}_i(t)\mathbf{W}^{\top}\mathbf{J}^{\top},
\end{equation}
where $\mathbf{J}$ is the Jacobian of the local affine approximation of the projective transformation. The projected Gaussians are sorted by depth and rendered through alpha compositing:
\begin{equation}
\mathbf{C}(\mathbf{p},t)
=
\sum_{i\in\mathcal{N}(\mathbf{p},t)}
\mathbf{c}_i(t,\mathbf{d})\,
\alpha_i(\mathbf{p},t)
\prod_{j<i}
\left(1-\alpha_j(\mathbf{p},t)\right),
\end{equation}
where $\mathcal{N}(\mathbf{p},t)$ denotes the depth-sorted Gaussians affecting
pixel $\mathbf{p}$, $\mathbf{d}$ is the viewing direction, and
$\mathbf{c}_i(t,\mathbf{d})$ is the view-dependent color evaluated from
$\mathbf{f}_i(t)$.

Based on the above rendering formulation, Prog4DGS represents a dynamic scene as a progressive set of compressed layers:
\begin{equation}
\widehat{\mathcal{G}}
=
\{\widehat{\mathcal{G}}_{\ell}\}_{\ell=0}^{L-1},
\end{equation}
where $\widehat{\mathcal{G}}_0$ is a compact base layer and
$\{\widehat{\mathcal{G}}_{\ell}\}_{\ell=1}^{L-1}$ are enhancement layers.
At level $K$, the received layers are decoded and accumulated as
\begin{equation}
\widetilde{\mathcal{G}}^{K}(t)
=
\bigcup_{\ell=0}^{K}
\widetilde{\mathcal{G}}_{\ell}(t),
\quad
\widetilde{\mathcal{G}}_{\ell}
=
\mathcal{D}_{\ell}(\widehat{\mathcal{G}}_{\ell}),
\quad
K\in\{0,\ldots,L-1\},
\end{equation}
where $\mathcal{D}_{\ell}$ reconstructs renderable Gaussian primitives from the
$\ell$-th compressed layer. The corresponding image is rendered by
\begin{equation}
\widehat{\mathbf{I}}^{K}(t)
=
\mathcal{R}\left(\widetilde{\mathcal{G}}^{K}(t)\right),
\end{equation}
where $\mathcal{R}(\cdot)$ denotes the Gaussian splatting renderer described
above.
This formulation enables one compressed Gaussian stream to support multiple quality levels under the same renderer. 
The following sections present progressive layer construction, decoded-level refinement, and progressive Gaussian layer compression.

\subsection{Spatio-Temporal Importance-Guided Layering}
\label{Sec: importance_layering}
Progressive layer construction requires a proper ordering of Gaussians, since different Gaussians contribute differently to dynamic scene representation and influence the representative quality at each progressive level.
For 4DGS, this importance is determined by both spatial rendering contribution and temporal variation across frames.
Therefore, we combine spatial and temporal gradients with rendering-aware factors, including visibility, projected radius, and opacity, to estimate Gaussian importance. 
The estimated scores rank Gaussians for progressive layer construction.

\subsubsection{Spatio-Temporal Importance Estimation}
\label{Sec: importance_score_estimation}
We utilize gradient responses to measure Gaussian importance, since the rendering loss gradient reflects the dependence of reconstruction quality on each Gaussian. 
For dynamic scenes, this dependence should be evaluated over both spatial and temporal attributes, as dynamic Gaussians may contribute to time-varying content across frames.
Given a set of training views $\mathcal{C}$, we accumulate visibility-weighted gradient magnitudes for each dynamic Gaussian:
\begin{equation}
\begin{aligned}
g_{\tau,i} &=
\sum_{c \in \mathcal{C}}
v_{i,c}
\left|
\frac{\partial \mathcal{L}_c}{\partial \tau_i}
\right|,
\qquad
g_{\mu,i} &=
\sum_{c \in \mathcal{C}}
v_{i,c}
\left\|
\frac{\partial \mathcal{L}_c}{\partial \mathbf{\mu}_i}
\right\|_2.
\end{aligned}
\label{eq:spatio_temporal_gradient}
\end{equation} 
$g_{\tau,i}$ and $g_{\mu,i}$ denote the accumulated temporal and spatial gradient magnitudes of Gaussian $i$, respectively. 
$\tau_i$ and $\boldsymbol{\mu}_i$ are its temporal and spatial centers, $v_{i,c}$ is its
visibility weight in view $c$, and $\mathcal{L}_c$ is the rendering loss. 
Since temporal and spatial gradients may have different scales, we normalize them separately across dynamic Gaussians and obtain $\bar{g}_{\tau,i}$ and $\bar{g}_{\mu,i}$. The normalized responses are combined into a spatio-temporal gradient score:
\begin{equation}
s_i^{\mathrm{grad}} =
\bar{g}_{\tau,i}
+ \lambda_{\mu}\bar{g}_{\mu,i},
\label{eq:temporal_score}
\end{equation}
where $\lambda_{\mu}$ controls the contribution of the spatial gradient response.


Gradient responses alone are unreliable for Gaussians observed in only a few views. 
Therefore, we modulate the gradient score with rendering-aware factors, including visibility frequency $\nu_i$, average projected radius $r_i$, and average opacity $\bar{\alpha}_i$. The final importance score is defined as:
\begin{equation}
s_i
=
s_i^{\mathrm{grad}}
(\nu_i+\epsilon)^{\beta}
(r_i+\epsilon)^{\gamma_r}
(\bar{\alpha}_i+\epsilon)^{\gamma_{\alpha}},
\label{eq:dynamic_importance_score}
\end{equation}
where $\beta$, $\gamma_r$, and $\gamma_{\alpha}$ control the influence of the three rendering-aware factors.


For static Gaussians, the importance score is computed from spatial rendering sensitivity. 
We use the normalized screen-space gradient $\bar{g}_{\mathbf{u},i}$ as $s_i^{\mathrm{grad}}$, and compute the final score with the same rendering-aware factors.

\subsubsection{Progressive Layer Construction}
\label{Sec: progressive_layer_construction}
Given the importance scores, near-zero-score Gaussians with negligible reconstruction contribution are first removed. 
The retained Gaussians are then ranked in descending order, yielding an importance ordering $\pi$ with $s_{\pi_1}\ge s_{\pi_2}\ge \cdots \ge s_{\pi_N}$, where $N$ denotes the number of retained Gaussians.
With $L$ progressive layers, the target cumulative number of Gaussians up to level $\ell$ is defined as:
\begin{equation}
n_{\ell}=n_0 b^{\ell}, \quad \ell=0,\ldots,L-1,
\label{eq:cumulative_count}
\end{equation}
where $n_0$ is the size of the base layer. 
Following GoDe~\cite{di2025gode}, the growth factor $b$ is computed by:
\begin{equation}
b=
\exp\left(
\frac{\log N-\log n_0}{L-1}
\right).
\label{eq:growth_factor}
\end{equation}
The last level therefore contains all retained Gaussians, with $n_{L-1}=N$.

Given the importance ranking $\pi$, the $\ell$-th progressive layer is defined as:
\begin{equation}
\mathcal{G}_{\ell}
=
\begin{cases}
\{\mathcal{G}_{\pi_j}\mid 1\le j\le n_0\}, & \ell=0,\\
\{\mathcal{G}_{\pi_j}\mid n_{\ell-1}<j\le n_{\ell}\}, & \ell>0.
\end{cases}
\label{eq:layer_assignment}
\end{equation}
The representation at progressive level $K$ accumulates layers from the base layer to the $K$-th enhancement layer:
\begin{equation}
\mathcal{G}^{K}(t)
=
\bigcup_{\ell=0}^{K}
\mathcal{G}_{\ell}(t).
\label{eq:cumulative_layer_set}
\end{equation}

Static and dynamic Gaussians are processed with their respective importance scores and merged layer by layer to form the final progressive hierarchy. 
This strategy preserves the main scene structure in early layers and allocates fine spatio-temporal details to later enhancement layers.

\begin{figure*}[t]
\centering
\includegraphics[width=\textwidth]{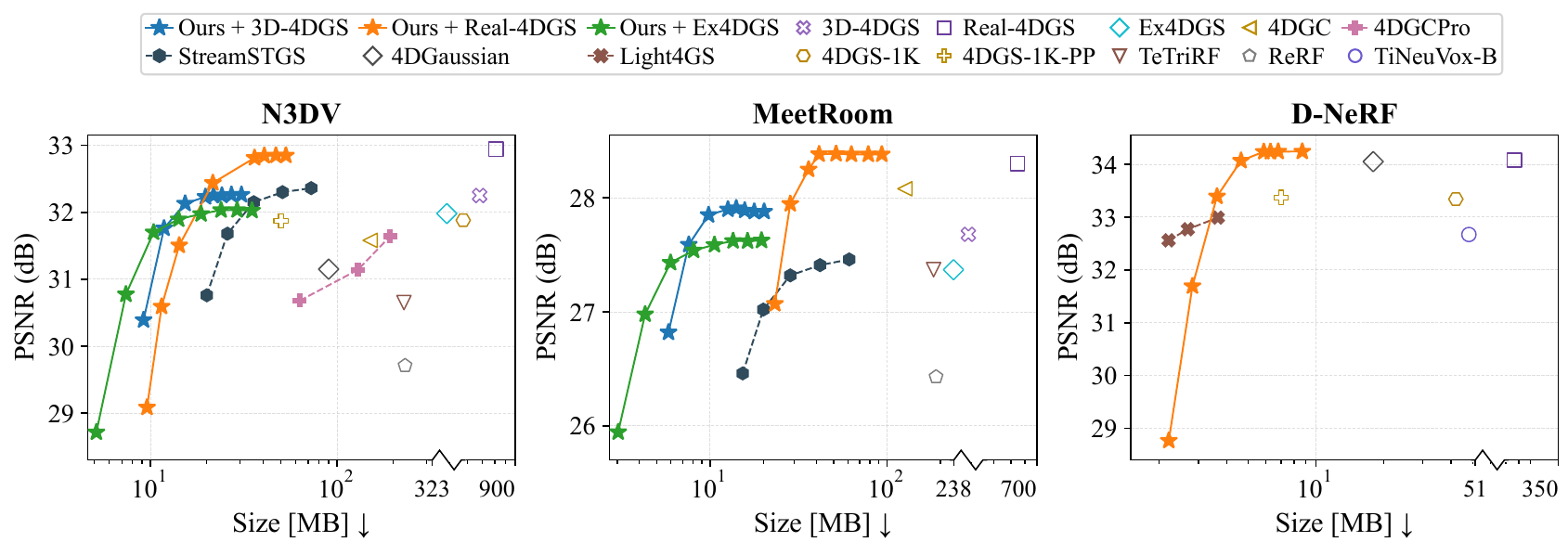}
\caption{Rate-distortion curves on N3DV, MeetRoom, and D-NeRF. Solid curves denote Prog4DGS results obtained by progressively decoding successive levels from one compressed model. Dashed curves and isolated markers denote existing methods evaluated at fixed rate-quality operating points.}
\label{fig:rd_curve_main}
\end{figure*}

\subsection{Stochastic Level Distillation}
\label{Sec: LoD_distillation}
The progressive hierarchy is constructed by reorganizing a Gaussian model that was originally optimized as a complete set of primitives. 
Although importance-guided ordering provides meaningful progressive layers, the cumulative representations at early levels are not explicitly optimized for independent rendering and suffer from degraded visual quality.
Directly fitting ground-truth can be challenging for capacity-limited representations. 
The frozen full model provides a more attainable reference based on an already optimized scene, guiding the refinement of partial representations. 
Ground-truth supervision is retained as the final target to preserve reconstruction fidelity and correct potential teacher artifacts.
This leads to our Stochastic Level Distillation strategy.

Specifically, at each training iteration, we randomly sample a progressive level $K\in\{0,\ldots,L-1\}$ and render the corresponding cumulative layer set $\mathcal{G}^{K}(t)$ defined in Eq.~\eqref{eq:cumulative_layer_set}. 
Instead of optimizing levels in a fixed order, stochastic sampling exposes the student model to different quality levels during training and reduces the bias toward a single rate point. 
We formulate the distillation as a teacher-student optimization. 
The teacher is the complete Gaussian model and remains fixed, while the student is the progressive hierarchy being optimized. 
For the same viewpoint and timestamp, the sampled student level generates $\mathbf{I}^{K}$, and the teacher produces $\mathbf{I}^{T}$. 
Given the ground-truth image $\mathbf{I}^{\mathrm{GT}}$, the training objective is:
\begin{equation}
\mathcal{L}_{\mathrm{distill}}
=
\mathcal{L}_{\mathrm{rec}}(\mathbf{I}^{K},\mathbf{I}^{\mathrm{GT}})
+
\lambda_{\mathrm{kd}}
\mathcal{L}_{\mathrm{rec}}(\mathbf{I}^{K},\mathbf{I}^{T}).
\label{eq:kd_loss_method}
\end{equation}
$\mathcal{L}_{\mathrm{rec}}$ denotes the image reconstruction loss, and $\lambda_{\mathrm{kd}}$ controls the teacher guidance.
The ground-truth term preserves image fidelity, while the teacher term transfers the full-model rendering reference to the sampled progressive level.
After distillation, different progressive levels can provide more faithful reconstructions from the same layered representation.

\begin{figure*}[t]
\centering
\includegraphics[width=0.97\textwidth]{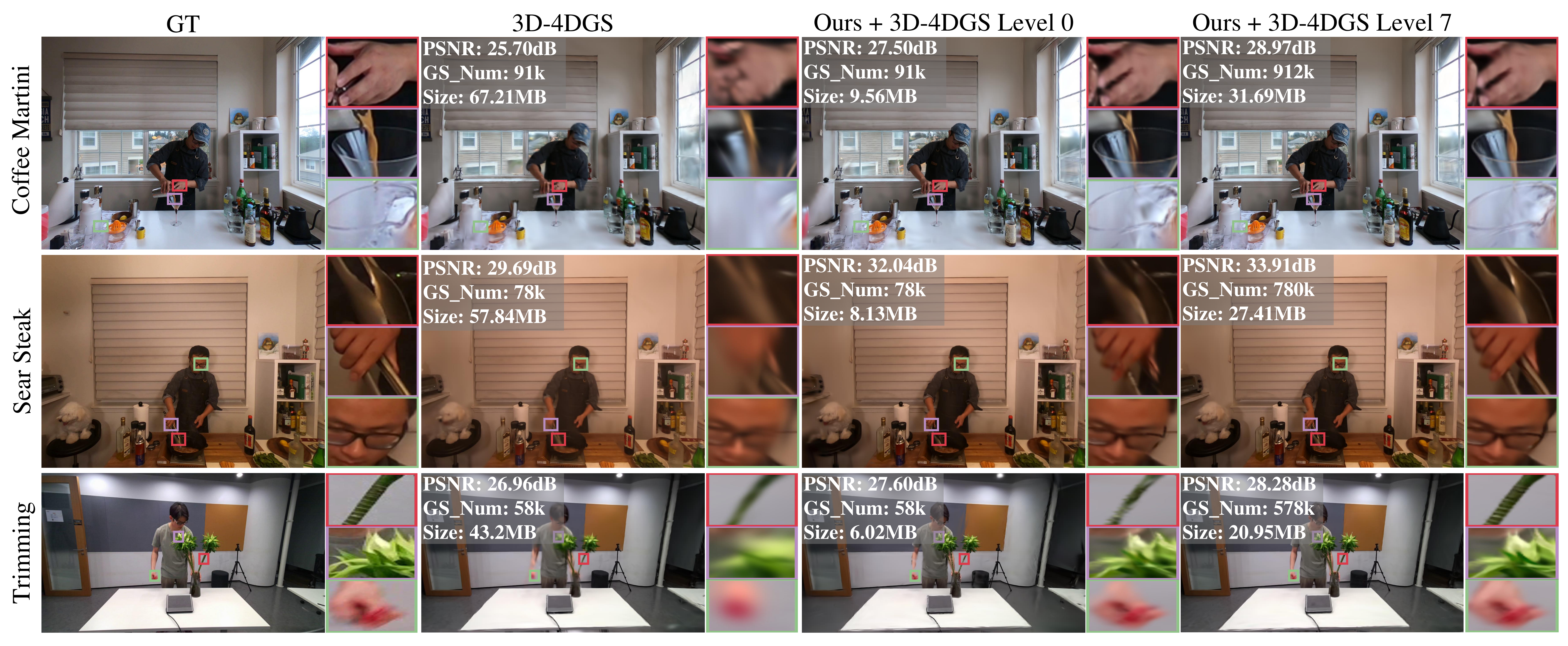}
\caption{Qualitative comparison on N3DV and MeetRoom. 
The 3D-4DGS baseline is evaluated under a matched Gaussian budget for comparison with early progressive levels. 
}
\label{fig:comparison_n3v_meet}
\end{figure*}

\subsection{Progressive Gaussian Layer Compression}
\label{Sec: adaptive_compression}
After stochastic level distillation, the progressive representation still requires substantial storage, which limits its practicality for transmission and deployment. 
Therefore, we introduce Progressive Gaussian Layer Compression, which compresses each layer into a compact representation while preserving the visual quality of each progressive level.

Under cumulative decoding, different layers exhibit different compression sensitivities. 
A distortion introduced in an early layer would affect more progressive levels, while errors in later enhancement layers mainly influence high-quality refinements. 
This motivates a layer-dependent compression strategy. 
The base layer is encoded with high precision to preserve the quality of the initial decoded level. 
Early enhancement layers use mixed-precision quantization, keeping key geometric and temporal attributes at higher precision while quantizing the remaining attributes more compactly. 
Later enhancement layers further apply codebook coding to high-dimensional appearance features, since these layers mainly contribute to high-quality detail refinement.

After layer-dependent quantization, the compressed attributes are serialized and entropy-coded independently for each layer. 
Before entropy coding, we reorder Gaussians within each layer according to the Morton order of their normalized 3D centers. 
This operation only changes the serialization order and does not modify Gaussian parameters. 
By placing spatially neighboring Gaussians close in the bitstream, Morton reordering increases local correlation and improves lossless coding efficiency.

For the codebook coding used in later enhancement layers, we further apply K-means to high-dimensional REST SH features. 
Given a feature vector $\mathbf{r}_i$ for Gaussian $i$, the codebook is optimized by:
\begin{equation}
\min_{\{\mathbf{c}_m\}_{m=1}^{K_c},\{a_i\}}
\sum_i
\left\|
\mathbf{r}_i-\mathbf{c}_{a_i}
\right\|_2^2,
\quad
a_i\in\{1,\ldots,K_c\},
\label{eq:kmeans_method}
\end{equation}
where $\mathbf{c}_m$ denotes the $m$-th codeword and $a_i$ is the codeword index assigned to $\mathbf{r}_i$. 

This compression pipeline reduces the storage cost of each layer while preserving the reconstruction quality of the progressively decoded representations.

\section{Experiments}
\label{Sec: experiments}

\subsection{Experimental Setup}
\label{Sec: experimental_setup}

\subsubsection{Datasets and Metrics}
We evaluate our method on three widely used dynamic-scene datasets: N3DV~\cite{li2022neural}, MeetRoom~\cite{li2022streaming}, and D-NeRF~\cite{pumarola2021d}.
The datasets are processed using the pre-processing protocols and data splits of the previous methods.
We employ PSNR, SSIM, and LPIPS to measure the representation quality.
We also report the model size and FPS.

\subsubsection{Implementation Details}
We apply our Prog4DGS to three typical 4DGS-based dynamic scene reconstruction methods ($i.e.$,  3D-4DGS~\cite{oh2025hybrid}, Real-4DGS~\cite{yang2024real}, and Ex4DGS~\cite{lee2024fully}).
All experiments are implemented in PyTorch on a single NVIDIA RTX 3090 GPU. 
We employ $L=8$ progressive levels and set the base-layer size to $n_0 = 0.1N$. 
Stochastic level distillation is run for $10{,}000$ iterations, and the compressed layers are entropy-coded with LZMA.
More details are provided in \textbf{Appendix}.



\subsection{Quantitative Results}
\label{Sec:  Quantitative Results}
As shown in Fig.~\ref{fig:rd_curve_main}, we compare Prog4DGS with representative NeRF-based 
~\cite{wu2024tetrirf, wang2023neural, fang2022fast} 
and Gaussian-based dynamic scene methods ~\cite{hu20254dgc, zheng20264dgcpro, ke2026streamstgs} on the rate-distortion plane. 
Although Prog4DGS produces multiple rate points through progressive decoding after a single training process, it achieves competitive rate-distortion performance against existing single-rate methods across the three benchmarks. 
The competitive rendering quality is mainly supported by spatio-temporal importance-guided layering and stochastic level distillation, while the storage reduction is achieved through progressive Gaussian layer compression. 
These results verify that Prog4DGS provides flexible rate-quality control without generating separate models for different storage budgets.

\subsection{Qualitative Results}
\label{Sec: Qualitative Results}
Fig.~\ref{fig:comparison_n3v_meet} compares the base layer of Prog4DGS with independently trained compact 3D-4DGS models on N3DV and MeetRoom.
The baselines are trained from scratch with the same Gaussian budgets as the corresponding Prog4DGS base layers, ensuring matched representation capacity without additional encoding or post-hoc compression.
Despite the limited Gaussian budget, Prog4DGS better preserves scene structures and dynamic details by inheriting the optimized structure of the pretrained full model and refining it through distillation. 
As enhancement layers are added, fine details are progressively recovered, further improving visual fidelity.

\begin{table}[t]
\centering
\footnotesize
\setlength{\tabcolsep}{0.6pt}
\renewcommand{\arraystretch}{1.03}
\begin{tabular}{@{}c@{\hspace{2pt}}ccc@{\hspace{2.5pt}}ccc@{\hspace{2.5pt}}ccc@{}}
\toprule
& \multicolumn{3}{c}{\textbf{Only Layering}}
& \multicolumn{3}{c}{\textbf{+ Distillation}}
& \multicolumn{3}{c}{\textbf{+ Compression}} \\
\cmidrule(lr){2-4} \cmidrule(lr){5-7} \cmidrule(lr){8-10}
L
& PSNR$^{\uparrow}$ & SSIM$^{\uparrow}$ & Size$^{\downarrow}$
& PSNR$^{\uparrow}$ & SSIM$^{\uparrow}$ & Size$^{\downarrow}$
& PSNR$^{\uparrow}$ & SSIM$^{\uparrow}$ & Size$^{\downarrow}$ \\
\midrule
0 & 22.57 & 0.838 & 21.2  & 30.41 & 0.928 & 21.2  & 30.39 & 0.927 & 9.2  \\
1 & 26.47 & 0.892 & 33.9  & 31.79 & 0.941 & 33.9  & 31.76 & 0.941 & 11.8 \\
2 & 29.97 & 0.926 & 50.9  & 32.17 & 0.945 & 50.9  & 32.13 & 0.945 & 15.3 \\
3 & 31.70 & 0.940 & 72.1  & 32.27 & 0.947 & 72.1  & 32.23 & 0.946 & 19.7 \\
4 & 32.12 & 0.945 & 97.8  & 32.29 & 0.947 & 97.8  & 32.25 & 0.947 & 21.7 \\
5 & 32.20 & 0.946 & 127.3 & 32.30 & 0.947 & 127.3 & 32.25 & 0.947 & 24.1 \\
6 & 32.22 & 0.946 & 165.4 & 32.31 & 0.948 & 165.4 & 32.26 & 0.947 & 27.1 \\
7 & 32.22 & 0.946 & 212.1 & 32.31 & 0.948 & 212.1 & 32.26 & 0.947 & 30.7 \\
\bottomrule
\end{tabular}
\caption{Ablation study of the main components on N3DV. L denotes the level, and model size is measured in MB.}
\label{tab:ablation_stage_summary}
\end{table}

\begin{figure*}[t]
\centering
\includegraphics[width=0.98\textwidth]{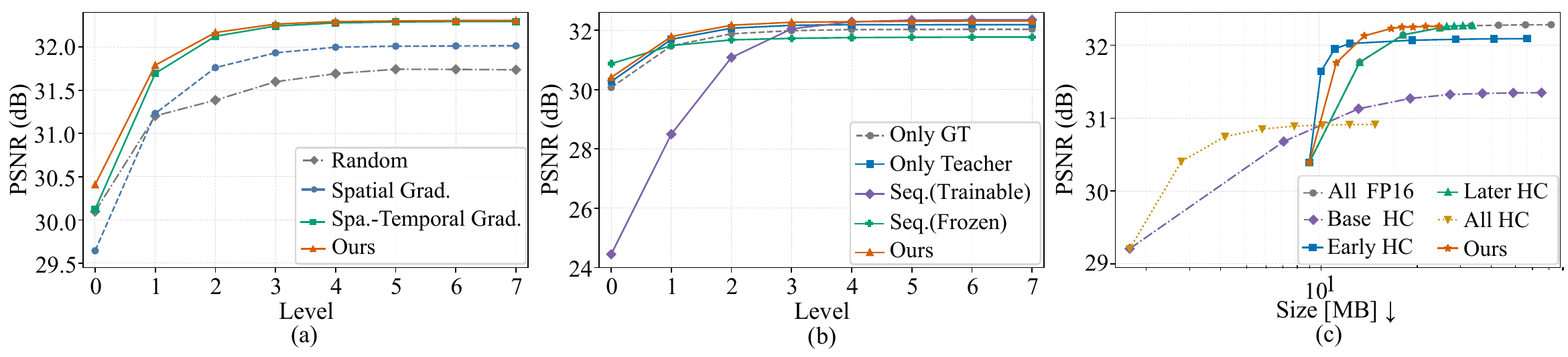}

\caption{Ablation studies of Prog4DGS components.
(a) Importance scoring strategies for progressive
layer construction.
(b) Optimization strategies for stochastic level
distillation, where Seq. denotes sequential optimization
with previous layers either trainable or frozen.
(c) Rate-distortion curves for different layer
compression strategies, where HC denotes high compression.}
\label{fig:ablation_lod_curves}
\end{figure*}

\begin{figure}[t]
\centering
\includegraphics[width=0.95\columnwidth]{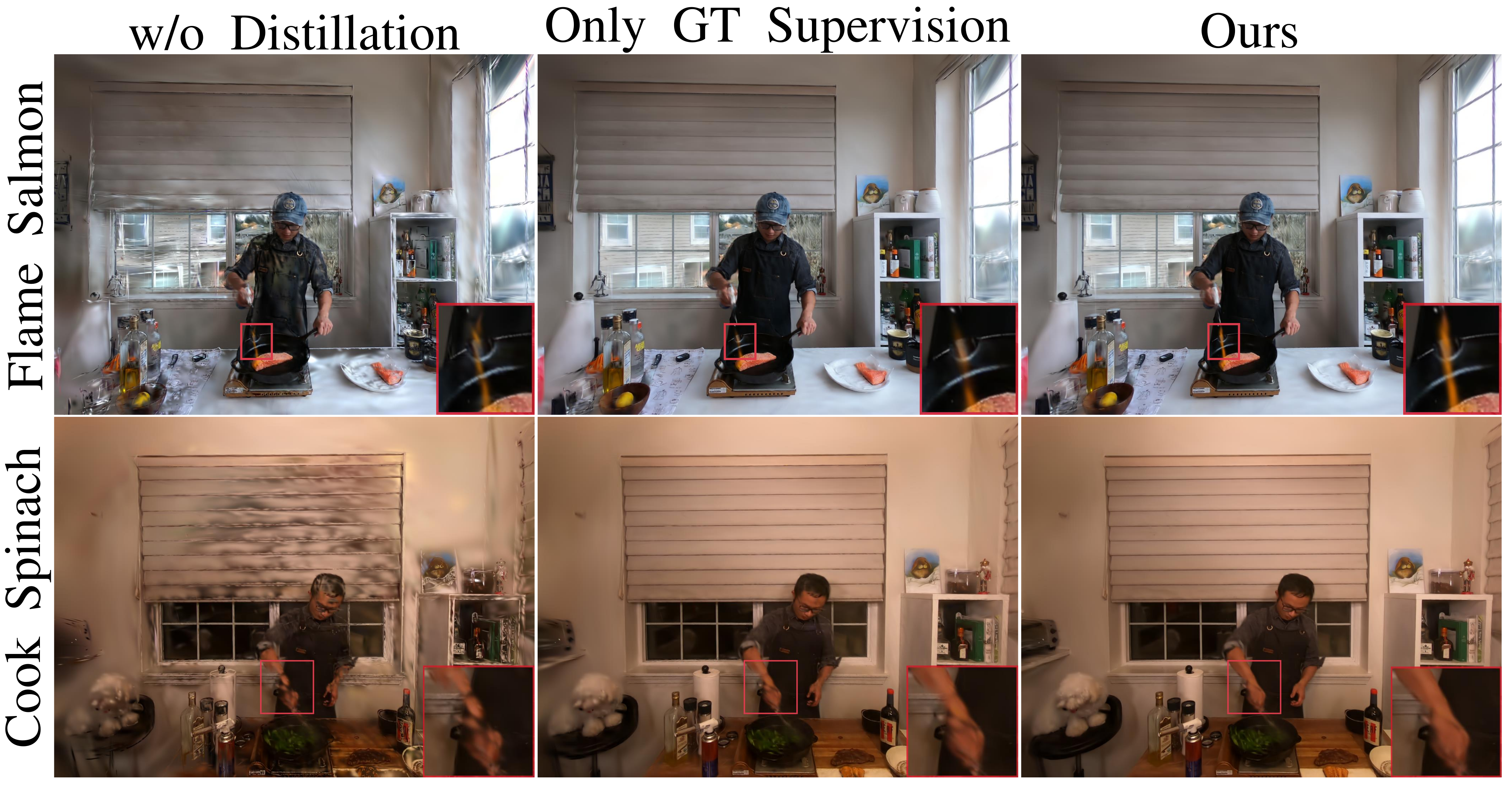}
\caption{Qualitative ablation of stochastic level distillation. 
}
\label{fig:distill_ablation}
\end{figure}

\subsection{Ablation Study}
\label{Sec: ablation}
To validate the effectiveness of each component in Prog4DGS, we conduct ablation studies on N3DV using 3D-4DGS~\cite{oh2025hybrid} as the source representation.

\subsubsection{Effect of Pipeline Components}
Table~\ref{tab:ablation_stage_summary} reports the contribution of the main components in Prog4DGS. 
Importance-guided layering provides the progressive structure by organizing the pretrained Gaussian model into ordered layers, however, early levels show substantial quality degradation when rendered independently. 
Stochastic level distillation greatly improves reconstruction quality across all progressive levels, with the largest gain at level 0 from 22.57 dB to 30.41 dB. 
Progressive Gaussian layer compression further reduces the model size at each progressive level, while introducing only minor quality degradation.

\subsubsection{Analysis of Layer Construction}
Fig.~\ref{fig:ablation_lod_curves} (a) evaluates the importance scoring strategy for progressive layer construction. 
Random splitting yields the lowest PSNR, as it neglects the non-uniform contribution of Gaussian primitives in dynamic scene representation, leading to suboptimal layer assignment. 
Spatial-gradient scoring improves the ordering by measuring spatial rendering contribution, yet remains insufficient for dynamic scenes where temporal variations across frames also need to be considered. 
Incorporating temporal gradients consistently improves reconstruction quality over progressive levels, demonstrating the necessity of temporal cues in dynamic Gaussian layering. 
The full strategy further integrates visibility, projected radius, and opacity factors to obtain more reliable importance estimation, achieving the best performance and validating the proposed spatio-temporal importance-guided layering.

\subsubsection{Analysis of Stochastic Level Distillation}
Fig.~\ref{fig:ablation_lod_curves} (b) compares different level distillation strategies. 
GT-only supervision lacks guidance from the complete Gaussian model and may overfit training views. Sequential optimization with previous layers trainable biases shared early layers toward higher levels, degrading low-level quality, while freezing previous layers limits the adaptation of later levels.
Our stochastic level distillation samples different progressive levels during training and combines ground-truth supervision with complete-model guidance, yielding more balanced reconstruction quality across the hierarchy.
The qualitative comparison in Fig.~\ref{fig:distill_ablation} further shows that the proposed strategy restores clearer local structures and dynamic details.

\subsubsection{Analysis of Progressive Gaussian Layer Compression}
Fig.~\ref{fig:ablation_lod_curves} (c) compares different layer compression strategies. 
Uniform high compression greatly reduces size but causes clear quality degradation. Compressing the base layer or early enhancement layers is also harmful, since these layers affect many progressive levels. 
Later enhancement layers are less sensitive to compact coding because they mainly contribute to detail refinement. 
Our layer-dependent strategy preserves early layers with higher precision and compresses later layers more compactly, achieving a better rate-distortion trade-off.

\section{Conclusion}
\label{Sec: conclusion}
This paper has presented Prog4DGS, a post-hoc progressive framework that converts pretrained 4DGS models into a single progressive representation for dynamic scene rendering.
Prog4DGS organizes a pretrained dynamic Gaussian model into progressive layers, refines early decoded levels through stochastic level distillation, and further compacts the layered representation with progressive Gaussian layer compression. 
As a result, Prog4DGS provides multiple rate-quality operating points without generating and storing separate models for different rate targets.
Extensive experiments on multiple datasets and 4DGS baselines show that Prog4DGS substantially reduces storage cost while preserving competitive reconstruction quality across progressive levels.

\section*{Acknowledgements}
This work was supported by the National Natural Science Foundation of China (Grant No.62601535, 62571160, U26A2034), Engineering Technology R\&D Center of Guangdong Provincial Universities (2024GCZX004), and the Pengcheng Laboratory.

\bibliography{reference}

\end{document}